\documentclass[conference]{IEEEtran}
\usepackage{times}
\usepackage[numbers]{natbib}
\usepackage{multicol}
\usepackage{graphicx}
\usepackage{amsmath,amssymb}
\usepackage{booktabs,tabularx}
\usepackage{subcaption}

\usepackage[bookmarks=true]{hyperref}

\newcommand{\method}{\textnormal{KalmanAgent}}

\newcommand{\history}{\mathcal H}

\title{KalmanAgent: Prediction and Update for Autonomous Dynamic Robotic Manipulation}
\IEEEoverridecommandlockouts
\author{Qijin Song, and Weibang Bai$^{\ast}$
\thanks{This work was supported by the Key Laboratory of Intelligent Perception and Human-Machine Collaboration (ShanghaiTech University), Ministry of Education. Corresponding author: Weibang Bai {\itshape (E-mail:wbbai@shanghaite- ch.edu.cn).}}
\thanks{Qijin Song and Weibang Bai are with the School of Information Science and Technology, ShanghaiTech University, Shanghai 201210, China.}
}

\begin{document}

\makeatletter
\newcommand{\titleNotes}{}
\newcommand{\saveTitleNote}[1]{\g@addto@macro\titleNotes{\footnotetext{\raggedright #1}}}
\makeatother
\twocolumn[{%
\let\thanks\saveTitleNote
\renewcommand\twocolumn[1][]{#1}%
\maketitle
\vspace{0pt}

\begin{center}
    \centering
    \captionsetup{type=figure}
    \includegraphics[width=1.0\linewidth]{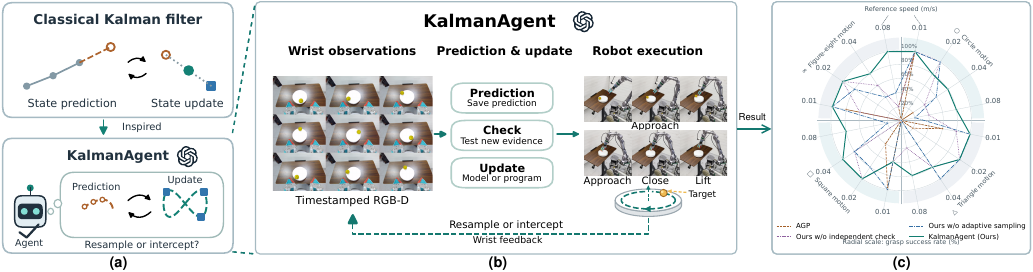}
    \vspace{0pt}
    \caption{\textbf{KalmanAgent for dynamic grasping.}
(a) The Kalman filter's prediction--update cycle inspires the agent.
(b) Wrist RGB-D guides prediction, checking, and updates before the robot intercepts and lifts the target.
(c) Grasp success rates for four methods across four motion families and four reference speeds.}

    \label{fig:teaser}
\end{center}
\vspace{0pt}
}]
\begingroup
\makeatletter
\let\@footnotetext\H@@footnotetext
\makeatother
\renewcommand{\thefootnote}{}
\titleNotes
\endgroup

\begin{abstract}
General-purpose robotic agents face significant end-to-end latency when performing dynamic manipulation, spanning from target observation capture to gripper closure. Targets move continuously throughout perception, reasoning, and execution, so grasps planned from stale observations frequently fail. This creates a core decision challenge for the agent, which needs to judge both when to acquire additional observations and when to commit to interception. We introduce KalmanAgent, a training-free framework that adapts the prediction and update principle of Kalman filtering to a frozen general-purpose agent. The framework builds on two complementary mechanisms. An independent check validates saved forecasts against fresh observations before model update. Adaptive sampling adjusts observation density based on prediction uncertainty. Experiments in a continuous physics simulation show substantial performance improvements over a strong agent baseline across 16 motion-speed conditions. Ablation studies confirm that both independent checking and adaptive sampling drive performance gains, with the largest margins at higher target speeds. Real-world validation on a quadruped manipulator further demonstrates the approach on physical hardware.
\end{abstract}

\section{Introduction}
\label{sec:intro}

How can a vision-language agent grasp a periodically moving object when substantial time elapses between observation and gripper closure? Consider the orange on the rotating platform in Fig.~\ref{fig:teaser}. Even if the agent locates the orange precisely, the platform continues to turn while the agent interprets the image, generates a grasp program, and executes it on the robot. To intercept the orange, the agent must anticipate where it will be when the gripper closes~\cite{dynamicgrasp2021,xie2026dynamicvla}.

Periodic motion gives the agent repeated opportunities to grasp the object. An observation that is too old to guide an immediate grasp can still help predict when the orange will return. For example, observations taken at different times allow the agent to estimate the radius and angular speed of the motion and plan a grasp on a later revolution. The agent must then decide whether its prediction is accurate enough to attempt the grasp or whether it should observe the object again.

Recent vision-language-action models use temporal context to anticipate object motion and overlap inference with execution to reduce delays~\cite{tempo2026,xie2026dynamicvla,reactive}. General-purpose vision-language agents can also interpret images, write programs, and control robots through tools~\cite{liang2023code,jia2026agent,openrua}. In particular, Agent as Policy (AGP)~\cite{jia2026agent} allows an agent to choose when to observe the scene and how to revise its actions. For a moving target, each additional observation takes time, during which the target may pass the intended grasp point~\cite{ruabench}. How can the agent use this flexibility to decide when to observe and when to act?

We introduce KalmanAgent, a training-free framework that adapts the prediction and update principle of Kalman filtering~\cite{kalman1960new} to a frozen vision-language agent (Fig.~\ref{fig:system}). Given the family of periodic motion, the agent estimates the trajectory parameters from time-stamped wrist RGB-D observations and synchronized robot poses. It then predicts the target's future positions, checks these predictions against subsequent observations, and updates the motion model.

The order of these operations matters. For example, a model may fit observations along two adjacent sides of a square path closely yet predict the next turn too early. If the agent first refits the model to observations of the turn, the revised fit can obscure the original timing error. KalmanAgent therefore saves its forecast before acquiring new observations. For each new frame, it compares the observed position with the position predicted for that frame's capture time. Only after this independent check does the agent use the new observations to update the model.

The same example illustrates why the timing of observations matters. Closely spaced frames near a corner help determine when the target turns, whereas frames spread over a longer interval reveal more of the path. KalmanAgent adjusts the number and timing of observations according to the prediction errors, the portion of the path already observed, and the age of the observations. Once the agent commits to interception, it uses the updated model to predict the target position at the estimated arrival time of the gripper.

Our main contributions are as follows.
\begin{itemize}
    \item We introduce KalmanAgent, a training-free framework that enables a frozen coding agent to predict periodic target motion and plan an interception without a dedicated detector or tracker.
    \item We combine independent forecast checking with active sampling so that the agent can assess its predictions on fresh observations and decide when to gather additional evidence before grasping.
    \item We evaluate KalmanAgent in MuJoCo, where physics advances throughout sensing, reasoning, and execution. Across four motion families and four speeds, KalmanAgent succeeds in $71/80$ attempts compared with $22/80$ for AGP. Ablations show the largest gains at higher speeds. We also demonstrate real-world dynamic grasping on a quadrupedal manipulator platform, which intercepts and grasps an orange on a rotating platform.
\end{itemize}

\section{Related Work}
\label{sec:related}

\subsection{Vision-Language-Action Models}
Vision-language-action (VLA) models map visual observations and language instructions to robot actions. RT-1~\cite{rtone} learns instruction-conditioned control from large-scale robot demonstrations, while RT-2~\cite{rttwo} and OpenVLA~\cite{openvla2024} adapt pretrained vision-language models to action prediction. Training on data from multiple embodiments extends these capabilities across robot platforms~\cite{rtx,octo,gr00t}. Action chunking~\cite{act}, diffusion~\cite{diffusion}, and flow matching~\cite{pi0,pihalf} enable policies to generate sequences of continuous actions. For moving targets, the time between predicting and executing an action affects how quickly the robot can respond to changes in the scene~\cite{rtc2025,reactive}. DynamicVLA~\cite{xie2026dynamicvla} overlaps inference with execution, while TEMPO~\cite{tempo2026}, ReflexVLA~\cite{reflexvla}, and DSDyn-VLA~\cite{dsdyn} use temporal information to anticipate motion. We study a complementary decision that precedes execution. Given a predicted trajectory, should the agent attempt the next interception or wait for another observation?

\subsection{World Action Models}
World action models (WAMs) jointly model robot actions and future scene dynamics. Early generative approaches predict goal states in 3D~\cite{threevla}. DreamZero~\cite{dreamzero} jointly generates future video frames and robot actions, and AW-0~\cite{awzero} integrates this capability with code-based planning. WATCH~\cite{watch} learns transferable interactions from task-paired human videos, while DAWN~\cite{dawn} distills knowledge from a video model into an action policy. Predicted futures can also guide action selection and policy learning. CAG-WAM~\cite{cag} estimates the effect of a candidate action by comparing its predicted outcome with the expected evolution of the environment. EVO-WAM~\cite{evo} verifies generated video and action trajectories to select training examples. In KalmanAgent, verification takes place during the grasp attempt. The agent compares a saved prediction of the target position with a later RGB-D measurement at the corresponding time.

\subsection{Robot-Use Agents}
Robot-use agents interact with robots through tools for perception, computation, and control. Early language-guided systems select feasible skills~\cite{brohan2023can}, revise plans using environmental feedback~\cite{inner}, and translate instructions into executable programs~\cite{liang2023code} or spatial value maps~\cite{huang2023voxposer}. AGP~\cite{jia2026agent} and OpenRUA~\cite{openrua} give general-purpose agents direct access to robot interfaces. Recent studies explore how these capabilities transfer across dexterous hands~\cite{grimo} and open-weight models~\cite{unirua}. In mobile manipulation, MoMa-MO~\cite{song2026momamo} updates obstacle movability estimates from push feedback, while GazeSplat~\cite{liu2026gazesplat} links a user's gaze to persistent object instances so that the robot can retrieve a target outside its current view. The timing of tool calls becomes critical when the scene changes during reasoning. ChunkAct~\cite{xu2026chunkact} groups actions to reduce repeated inference, while continual agents maintain state across mobile manipulation tasks~\cite{continual}. Agents can also rehearse actions in simulation before physical execution~\cite{zhang2026waa,rsi}. RUABench~\cite{ruabench} evaluates the cost of reasoning delays by advancing simulation in real time during inference. Under such delays, KalmanAgent uses the errors in earlier predictions to decide when another camera observation would improve the grasp plan.

\subsection{Dynamic Grasping and Interception}
Dynamic grasping requires the gripper and the target to reach the same location at the same time. Visual servoing~\cite{servo} adjusts the approach as the target moves, while predictive planners~\cite{dynamicgrasp2021} use estimates of target motion to identify reachable grasps. To track rapidly moving objects, Wang et al.~\cite{wang2026eventpose} use an event camera to detect and track keypoints for 6-DoF pose estimation. Learned policies address adversarial target motion~\cite{graspirl} and multifingered grasping of unfamiliar moving objects~\cite{multi}. EARL~\cite{earl} couples eye-in-hand grasping with active pose estimation. For projectile interception, belief-space planning~\cite{thinkfast} accounts for uncertainty under a tight time constraint. Periodic motion gives the robot another opportunity to intercept the target on a later cycle. KalmanAgent uses this time to resolve uncertainty in the trajectory. For example, it can spread observations over a cycle to estimate the path or sample more frequently near a corner to determine when the target turns.

\begin{figure*}[t]
\centering
\includegraphics[width=1.0\linewidth]{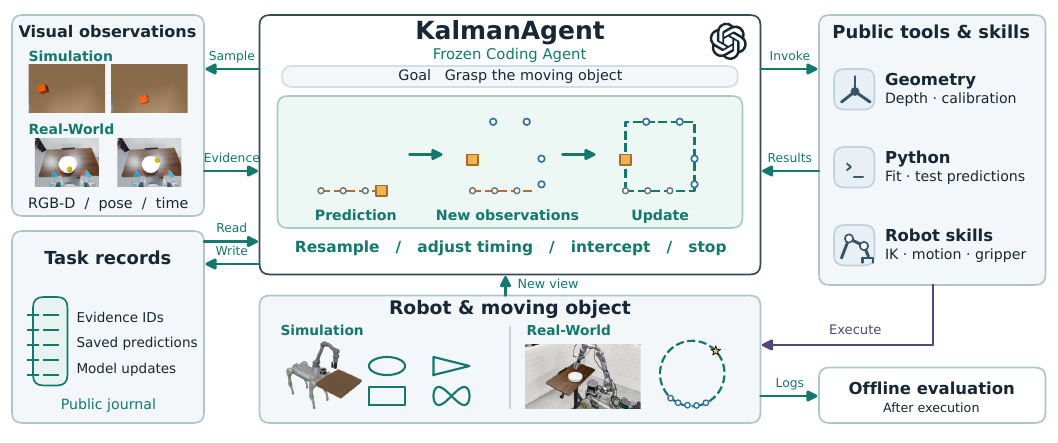}
\caption{\textbf{System overview of KalmanAgent.} A frozen coding agent implements a Kalman-inspired prediction-update cycle. It processes time-aligned RGB-D observations, invokes geometry, computation and robot control tools, executes dynamic grasping in simulation and on physical hardware.}
\label{fig:system}
\vspace{0pt}
\end{figure*}

\section{Method}
\label{sec:method}

\subsection{Agent Interface}
\label{sec:setting}
As shown in Fig.~\ref{fig:system}, a frozen vision-language agent interacts with the robot through shared tools and maintains a structured task record.
Given a language goal $g$, a frozen vision-language agent controls the robot through a tool set $\mathcal A$. Each interaction step $k$ occurs at physical time $t_k$, and the agent selects an action according to:
\begin{equation}
 a_k=\pi_\theta(g,\mathcal R_{k-1}^+,\history_k),\quad a_k\in\mathcal A,
 \qquad\theta\ \text{fixed},
 \label{eq:policy}
\end{equation}
where $\history_k$ contains raw tool outputs and saved programs from all prior steps, and the superscript $^+$ denotes the updated posterior internal state after processing step $k$. Available tools include RGB-D acquisition, depth and proprioception queries, numerical code execution, and robot motion commands.

To track models, forecasts, and observations across the workflow, the agent maintains a structured internal state:
\begin{equation}
 \mathcal R_k=(\mathcal M_k,\mathcal F_k,\mathcal E_k,\mathcal P_k,\mathcal Q_k),
 \label{eq:belief}
\end{equation}
with motion models and fitted parameters $\mathcal M_k$, saved time-stamped forecasts $\mathcal F_k$, indexed observations $\mathcal E_k$, action programs $\mathcal P_k$, and check results flags $\mathcal Q_k$.

\subsection{Prediction and Update}
\label{sec:revision}
The core of \method~operates as a closed-loop sequence: the agent first generates a motion forecast from existing observations, validates the forecast against newly acquired data, and then updates the model with the new observations.

\paragraph{Prediction}
Before acquiring new observations, the agent generates and saves a time-indexed prior motion forecast from the latest state, previous action, and elapsed time:
\begin{equation}
 \mathcal F_k^-=\operatorname{Predict}_\theta
 (\mathcal R_{k-1}^+,a_{k-1},\Delta t_k,\history_{k-1}),
 \label{eq:predict}
\end{equation}
where $\Delta t_k=t_k-t_{k-1}$, and the superscript $^-$ denotes a prior estimate before observation-based update. The agent generates numerical code to evaluate the motion model at specified future timesteps. If existing observations cannot constrain a reliable model, the agent may request additional images first. 

\paragraph{Independent Check}
New observations are first used to evaluate the saved forecast, not to refit the model directly. Let $\mathcal V_k=\{(t_i,\mathbf p_i)\}_{i=1}^{n}$ denote the set of $n$ valid observations collected after the forecast is stored. A measurement operator $H$ selects the position components used for validation. It yields the measurement vector $\mathbf z_i=H\mathbf p_i$ from the full observed target position. The corresponding predicted measurement is $\hat{\mathbf z}_i^-=H\hat{\mathbf p}_k^-(t_i)$, where $\hat{\mathbf p}_k^-(t_i)$ is the predicted target position at time $t_i$ extracted from $\mathcal F_k^-$. The innovation, or prediction residual vector, for each observation is:
\begin{equation}
 \boldsymbol\nu_i=H\mathbf p_i-H\hat{\mathbf p}_k^-(t_i),
 \qquad \epsilon_i=\|\boldsymbol\nu_i\|_2 .
 \label{eq:caseerror}
\end{equation}

All points in $\mathcal V_k$ are strictly excluded from the fitting used to generate the saved forecast. The resulting $\epsilon_i$ is thus a true prospective prediction error, and reprocessing old frames does not count as a new independent check.

\paragraph{Update}
After validation, the agent incorporates the new observations and updates the motion model, sampling plan, or action program:
\begin{equation}
 \mathcal R_k^+=\operatorname{Update}_\theta
 (\mathcal R_{k-1}^+,\mathcal F_k^-,e_k,\mathcal D_k,q_k),
 \label{eq:revise}
\end{equation}
where $e_k$ denotes new observations, $\mathcal D_k$ the full set of innovations and prediction errors from the independent check, and $q_k$ per-observation quality descriptors (visibility, depth validity, target ambiguity). Large prediction errors or poor geometric coverage trigger additional observations, adjusted sampling intervals, or model refitting. Invalid depth is marked as missing evidence and excluded from error calculation.

This predict-check-update cycle adopts the prediction-correction principle from Kalman filtering, adapted for vision-language agent decision-making. Instead of propagating a state covariance or computing a Kalman gain, the framework uses prospective prediction error directly to schedule observations and trigger execution.

\subsection{Adaptive Sampling}
\label{sec:adaptive-sampling}
Rather than using fixed acquisition intervals, the agent adjusts its observation schedule based on independent check results. For an observation window starting at time $t_s$, the agent selects an ordered set of time offsets $\Omega_k=(\delta_1,\ldots,\delta_N)$, where both the total frame count $N$ and the intervals $\delta_{j+1}-\delta_j$ are adjustable. The requested capture time for frame $j$ is $t_s+\delta_j$. For example, high prediction error around a trajectory turn can trigger denser sampling to resolve the motion.
To decide when the model is reliable enough to execute, we define a commitment gate that combines base validity checks, geometric coverage, and prospective prediction error. Let $G$ denote satisfaction of basic eligibility criteria (minimum point count, temporal span, depth consistency, in-sample fit residual, subset stability) and the agent's coverage judgment. Let $\tau_{\mathrm{pred}}$ be the maximum admissible prospective position error. Interception eligibility $A_k$ is given by:
\begin{equation}
 A_k=G\land(n>0)\land
   \bigl(\max_{1\le i\le n}\epsilon_i\le\tau_{\mathrm{pred}}\bigr).
 \label{eq:admissible}
\end{equation}

The error threshold is only evaluated when at least one valid independent observation exists ($n>0$). If $A_k$ fails, the agent may revise the model, request a new window with adjusted $\Omega_k$, or terminate. If passed, the agent may commit to interception using the updated model. The gate enforces a minimum evidence standard while leaving tool selection and observation scheduling fully to agent autonomy.

\subsection{Timestamped Visual Grounding}
\label{sec:vision}
All observations come from a wrist-mounted RGB-D camera. Per-frame timestamps and synchronized camera poses align moving-camera data with time-indexed forecasts. The agent requests a single frame or a burst sequence:
\begin{equation}
 \mathcal I_k=\{(I_i,D_i,t_i,\mathbf T_C^W(t_i))\}_{i=1}^{n_k}.
 \label{eq:burst}
\end{equation}
where $I_i$ is the RGB image, $D_i$ the depth map, $t_i$ the capture timestamp, and $\mathbf T_C^W(t_i)$ the camera-to-world transformation matrix at time $t_i$.

For each frame, the agent selects a target pixel $\mathbf u_i=[u_i,v_i,1]^\top$ in homogeneous coordinates. With optical-axis depth $d_i$ and camera intrinsics $\mathbf K_C$, the pixel is projected to 3D in the camera frame, then transformed to the world frame via the capture-time hand-eye calibration $\mathbf T_C^E$ (camera-to-end-effector transform) and proprioceptive end-effector pose $\mathbf T_E^W(t_i)$ (end-effector-to-world transform):
\begin{equation}
\begin{aligned}
 \mathbf p_i^C &=d_i\mathbf K_C^{-1}\mathbf u_i,\\
 \mathbf p_i^W &=\mathbf T_E^W(t_i)\mathbf T_C^E
 \mathbf p_i^C.
\end{aligned}
 \label{eq:geometry}
\end{equation}

\subsection{Robot Execution}
\label{sec:execution}

Once the interception gate is passed, the agent uses the updated motion model to predict the target position at the estimated end-effector arrival time, and delivers the target grasp pose to the robot execution layer. The execution layer first computes the target joint configuration via numerical inverse kinematics (IK). It then generates a smooth approach trajectory using joint-space cubic interpolation, which complies with the robot's joint velocity and acceleration limits.

\begin{figure*}[t]
\centering
\includegraphics[width=1.0\linewidth]{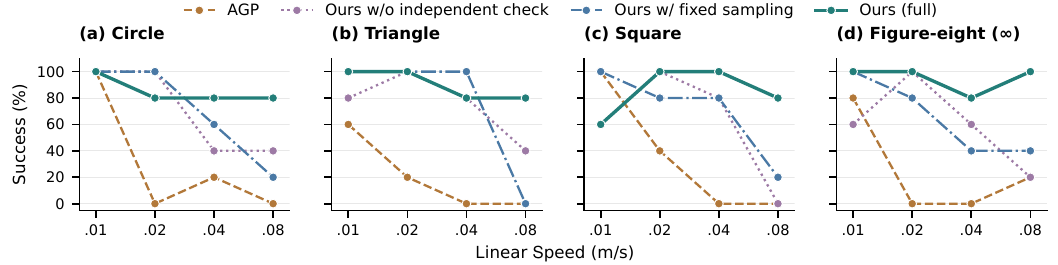}
\vspace{0pt}
\caption{\textbf{Success by motion and reference speed.} \textbf{Each point includes all five attempts in its condition, and all $320$ attempts contribute. Methods follow the table order, and each method is evaluated on the same sixteen conditions. Connecting lines are visual guides, not fitted response curves.}}
\label{fig:methodconditions}
\vspace{0pt}
\end{figure*}

\begin{figure}[t]
\centering
\includegraphics[width=1.0\linewidth]{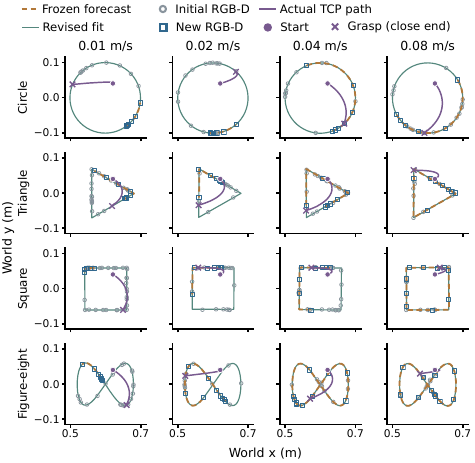}
\caption{Object motion trajectories and end-effector grasp paths across 16 simulation conditions (4 motion patterns × 4 speeds).}

\label{fig:revisioncases}
\end{figure}

\section{Experiments}
\label{sec:experiments}

\subsection{Experimental Setup}
\label{sec:platform}
We evaluate the proposed dynamic grasping framework on both a simulated platform and a physical robot system.

\paragraph{Simulation Platform}
All simulation experiments run in the MuJoCo physics engine~\cite{todorov2012mujoco}. The robot model includes a fixed-base six-axis Z1 manipulator, a parallel gripper, and an eye-in-hand RGB-D camera. Physics advances continuously at 500 Hz throughout observation, agent reasoning, and robot motion. The simulation does not pause for perception or planning steps. The agent receives RGB-D frames, per-frame calibration data, timestamps, and robot proprioception as inputs. Ground-truth target states are reserved exclusively for post-trial evaluation and are never exposed to the agent.

\paragraph{Physical Platform}
Real-world validation is performed on a Unitree B2 quadruped robot integrated with a Z1 robotic arm, with a Gemini 305 RGB-D camera mounted at the wrist. During task execution, the quadruped base remains in a stable standing posture, and only the manipulator performs perception and grasping motions. The agent uses time-aligned wrist RGB-D data, hand-eye calibration results, and proprioceptive feedback for target localization and motion estimation.

\subsection{Comparison and Ablations}
\label{sec:plannedcomparisons}
We reproduce AGP~\cite{jia2026agent} using its official agent client connected to the MuJoCo robot interface. Ours succeeds in $71/80$ attempts, compared with AGP's $22/80$. Pooled across motion families, their counts are $18/20$ versus $17/20$, $19/20$ versus $3/20$, $17/20$ versus $1/20$, and $17/20$ versus $1/20$ at increasing speeds. Fig.~\ref{fig:methodconditions} shows that the largest differences occur at higher speeds. Ours has a higher count in fourteen conditions, ties in one, and a lower count for square motion at $0.01$ m/s ($3/5$ versus $5/5$). Table~\ref{tab:plannedcomparisons} summarizes success across the sixteen conditions and completion time over successful attempts, both as mean $\pm$ sample SD. Because completion time is conditioned on success, the success counts should be considered alongside it.

\begin{table}[t]
\centering
\caption{\textbf{Method comparison and component ablations.} Each row uses $80$ trials with GPT-6.1 Sol/low. Time and tokens show mean $\pm$ standard deviation below, calculated only on successful trials.}
\vspace{0pt}
\label{tab:plannedcomparisons}
\setlength{\tabcolsep}{4pt}
\begin{tabularx}{\columnwidth}{@{}Xccc@{}}
\toprule
Method & Success (\%) & Time (min) & Tokens (M) \\
\midrule
\multicolumn{3}{@{}l}{\textit{Baseline}} \\
AGP~\cite{jia2026agent} & $27.50\pm37.15$ & $6.56\pm1.70$ & $0.79\pm0.17$ \\
\midrule
\multicolumn{3}{@{}l}{\textit{Ablations}} \\
Ours w/o independent check & $66.25\pm31.60$ & $2.95\pm1.09$ & $0.46\pm0.12$ \\
Ours w/o adaptive sampling & $70.00\pm35.02$ & $5.41\pm1.69$ & $0.66\pm0.16$ \\
\midrule
\textbf{\method~(Ours)} & $88.75\pm12.58$ & $5.71\pm2.43$ & $0.59\pm0.11$\\
\bottomrule
\end{tabularx}
\vspace{0pt}
\end{table}

\begin{table}[t]
\centering
\caption{\textbf{Agent and model/effort at square $0.08$ m/s.} Time and tokens show mean $\pm$ standard deviation below, calculated only on successful trials.}
\vspace{0pt}
\label{tab:model-effort}
\setlength{\tabcolsep}{4pt}
\begin{tabularx}{\columnwidth}{@{}Xccc@{}}
\toprule
Agent & Successes / Trials & Time (min) & Tokens (M) \\
\midrule
\multicolumn{3}{@{}l}{\textit{GPT-6 Sol / high}} \\
AGP~\cite{jia2026agent} & $3/10$ & $6.34\pm1.86$ & $0.94\pm0.31$ \\
\textbf{\method~(Ours)} & $7/10$ & $6.52\pm1.70$ & $0.89\pm0.29$ \\
\midrule
\multicolumn{3}{@{}l}{\textit{GPT-6.1 Sol / low}} \\
AGP~\cite{jia2026agent} & $3/10$ & $2.86\pm0.36$ & $0.37\pm0.06$ \\
\textbf{\method~(Ours)} & $7/10$ & $4.91\pm1.91$ & $0.48\pm0.03$ \\
\midrule
\multicolumn{3}{@{}l}{\textit{GPT-6.1 Sol / high}} \\
AGP~\cite{jia2026agent} & $4/10$ & $6.89\pm1.14$ & $0.85\pm0.13$ \\
\textbf{\method~(Ours)} & $9/10$ & $4.90\pm0.84$ & $0.68\pm0.12$ \\
\midrule
\multicolumn{3}{@{}l}{\textit{GPT-6 Astra / low}} \\
AGP~\cite{jia2026agent} & $5/10$ & $2.77\pm0.17$ & $0.32\pm0.02$ \\
\textbf{\method~(Ours)} & $9/10$ & $4.21\pm0.46$ & $0.46\pm0.04$ \\
\midrule
\multicolumn{3}{@{}l}{\textit{GPT-6 Astra / high}} \\
AGP~\cite{jia2026agent} & $2/10$ & $5.40\pm0.08$ & $0.61\pm0.07$ \\
\textbf{\method~(Ours)} & $10/10$ & $4.69\pm1.03$ & $0.63\pm0.13$ \\
\bottomrule
\end{tabularx}
\vspace{0pt}
\end{table}

We evaluate two ablation variants, each with the same sixteen conditions and five trials per condition. Ours w/o independent check removes the mandatory prospective-error gate while retaining Prediction and Update and optional checks. Ours w/ fixed sampling uses the same ten acquisition offsets in each observation window while retaining independent checking, and the agent can still request additional windows and choose when to act. The variants achieve $53/80$ and $56/80$ successes, respectively, compared with $71/80$ for \method~(Ours). At $0.04$--$0.08$ m/s, Ours records $34/40$ successes, while each ablation records $18/40$. The larger differences at these speeds are consistent with the value of testing forecasts on fresh evidence and adapting observation to unresolved motion models.

\subsection{Agent and Reasoning-Effort Comparison}
\label{sec:model-effort}
Table~\ref{tab:model-effort} compares AGP and Ours (the full method) on square motion at $0.08$ m/s. Each model/effort configuration has ten trials per method under the same scene and five-second scoring criterion. Ours has higher observed success counts in all five configurations, ranging from $7/10$ to $10/10$, compared with $2/10$ to $5/10$ for AGP. With GPT-6.1 Sol, increasing effort from low to high corresponds to $7/10$ to $9/10$ for Ours and $3/10$ to $4/10$ for AGP. With GPT-6 Astra, Ours records $9/10$ at low effort and $10/10$ at high effort, while AGP records $5/10$ and $2/10$, respectively. Higher effort does not uniformly increase the observed success count, and completion times are reported for their successful subsets.

\subsection{Real-world Evaluation}
\label{sec:real-world}

We demonstrate dynamic grasping on a physical Unitree B2/Z1 with a wrist-mounted Gemini 305 RGB-D camera. A frozen GPT-6.1 Sol agent (low reasoning effort) estimates the motion of an orange on a rotating platform. The agent selects target pixels from RGB images and projects aligned depth into the robot base frame using hand--eye calibration.

\begin{figure}[t]
  \centering
  \includegraphics[width=1.0\linewidth]{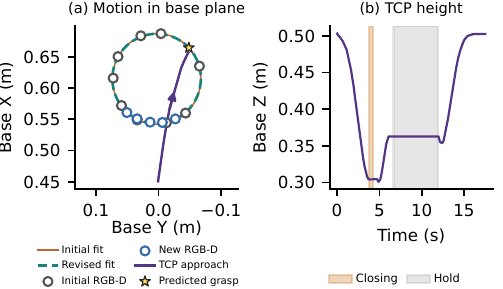}
  \caption{\textbf{Target motion and robot execution.} (a) Target fits, RGB-D observations, and TCP approach. (b) TCP height during grasping.}
  \label{fig:real-trajectories}
  \vspace{-4mm}
\end{figure}

In the first successful demonstration, the agent fit 12 observations and checked its frozen forecast on five new frames. The planar forecast error was $3.76$--$5.23$ mm, and the revised model estimated an angular speed of $0.284$ rad/s with a 3D RMS residual of $1.16$ mm over 17 observations. The measured TCP was $9.10$ mm from the commanded grasp point on arrival, and the arm held the orange for $5.28$ s before returning. In a subsequent successful trial with continuous logging, the agent viewed an initial RGB frame, a $3\times3$ montage of the initial sequence, and a strip of five independently acquired frames. Its numerical program used the corresponding depth arrays to reconstruct the target positions. The initial harmonic fit had a 3D RMS residual of $1.61$ mm. The frozen forecast differed from the five new positions by $3.10$--$5.26$ mm in 3D. The revised fit used all 14 points and estimated an angular speed of $0.581$ rad/s (Fig.~\ref{fig:real-trajectories}).

\begin{figure}[t]
  \centering
  \includegraphics[width=1.0\linewidth]{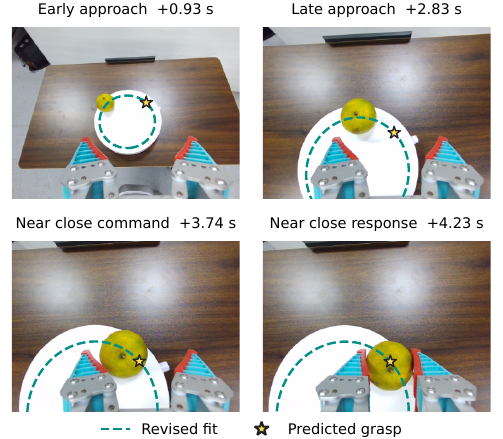}
  \caption{\textbf{Dynamic interception in the wrist camera.} Times are relative to motion start.}
  \label{fig:real-grasp}
  \vspace{-1mm}
\end{figure}

The executor selected an interception point using the revised forecast, estimated arm travel time, and nominal gripper closure time. It issued the close request $0.23$ ms after publishing the final approach setpoint. The close service returned $0.503$ s later. The arm then lifted, held for $5.31$ s, and returned to the observation pose. A fresh wrist image confirmed the orange between the jaws. Continuous joint feedback and RGB-D recorded at approximately 48 Hz and 10 fps, respectively, capture the approach and closure in this trial (Figs.~\ref{fig:real-trajectories} and~\ref{fig:real-grasp}).

In Fig.~\ref{fig:real-grasp}, the yellow star marks the predicted grasp location on the displayed trajectory. For visualization, we project the revised fit onto the disk and enlarge its radius by 15 percent. We place the star at the nearest fitted position to the commanded grasp point and apply the same display scaling. The executor uses the original 3D prediction.

\section{Conclusion}
\label{sec:conclusion}

We presented \method, a training-free dynamic manipulation framework that adapts the Kalman-filter prediction-and-update principle to a coding agent. The agent stores time-stamped motion forecasts before collecting new observations, validates forecasts on independent fresh data, and only then updates motion models and action programs. Guided by prediction error, geometric coverage, and evidence age, it adaptively schedules sampling and decides interception timing without a dedicated detector or tracker.
Evaluated across 16 motion-speed conditions in continuously advancing MuJoCo simulation, \method~achieves 71/80 grasp success, substantially outperforming the AGP baseline (22/80). Ablations confirm that both independent forecast checking and adaptive sampling drive the improvement, with the largest gains at higher speeds. This advantage persists across all tested model and reasoning-effort configurations, and physical trials on a Unitree B2 and Z1 with a wrist-mounted RGB-D camera validate the workflow on a real quadrupedal manipulator platform.

Despite these gains, KalmanAgent has two practical limitations. First, it relies on periodic motion to defer interception to a later cycle. A nonperiodic target may never return to the planned grasp point. Second, the robot base remains stationary, so the arm cannot pursue a target once it moves beyond reach. Future work will extend KalmanAgent to mobile manipulation of objects with nonperiodic motion by incorporating online motion prediction and adaptive coordination between locomotion and manipulation. For example, an agent could predict a thrown object's landing site from its trajectory, navigate there, and search nearby to retrieve it.

\clearpage
\bibliographystyle{plainnat}
\bibliography{references}
\end{document}